\documentclass[conference]{IEEEtran}
\IEEEoverridecommandlockouts
\usepackage{cite}
\usepackage{amsmath,amssymb,amsfonts}
\usepackage{algorithmicx}
\usepackage{graphicx}
\usepackage{textcomp}
\usepackage[many]{tcolorbox}
\usepackage{xcolor}
\def\BibTeX{{\rm B\kern-.05em{\sc i\kern-.025em b}\kern-.08em
    T\kern-.1667em\lower.7ex\hbox{E}\kern-.125emX}}
\usepackage{enumitem}
\setlist{nolistsep}
\usepackage{booktabs}
\usepackage{multirow}
\usepackage{tabularx}
\usepackage{tablefootnote}
\usepackage{siunitx}
\usepackage{ragged2e}
\usepackage{threeparttable}
\usepackage{array}
\usepackage{algorithm}
\usepackage{algpseudocode}
\usepackage{hyperref}
\usepackage[justification=centering]{caption}
\hypersetup{
    colorlinks=false,
    pdfborder={0 0 0}
}

\usepackage{etoolbox}
\definecolor{main}{HTML}{373737}
\definecolor{sub}{HTML}{c5c6d0}

\newtcolorbox{titledBox} {
    space to upper,
    skin=bicolor,
    colbacklower=main,
    collower=sub,
    halign=left,
    valign=center,
    halign lower=flush right
}

\author{
    \IEEEauthorblockN{Jikesh Thapa, Yazan Otoum, Wenjun Lin}
    \IEEEauthorblockA{
    \textit{Algoma University}, Ontario, Canada \\
    Emails: \{jithapa, otoum, randy.lin\}@algomau.ca}
}
    
\title{Quantifying Empathy and Clinical Safety in Patient-Facing Conversational Agents: A Weight-Adjustable Framework}

\title{Trustworthy LLMs for Healthcare: Benchmarking Clinical Safety, Empathy, and Sycophancy}

\date{August 2026}

\AfterEndEnvironment{enumerate}{\vskip-\lastskip}
\begin{document}
\maketitle

\begin{abstract}
Deploying Large Language Models in automated medical screening and recommendation systems requires balancing clinical precision with empathetic, patient-centred communication. However, traditional language metrics fail to assess clinical safety, and standard evaluation paradigms struggle with the structural tension between optimizing empathy and maintaining factual accuracy, often leading to ungrounded medical advice, sycophantic compliance, or cold, preachy refusals. To address these challenges, this paper presents a safety-gated, dual-pillar quantitative evaluation framework. Our approach decouples evaluation into clinical integrity ($S_I$) and relational empathy ($S_E$), introducing two primary indices: the Clinical Chatbot Index (CCI) for standard clinical intake and the Informative Warm Refusal Index (IWRI) for managing unsafe or out-of-scope requests. We benchmark five frontier and domain-specialized LLMs (Gemma 4, Qwen-3.6, MedGemma-1.5, Gemini 3.5, and ChatGPT-5.5) across a curated dataset of 500 physical and mental health queries. Experimental results demonstrate that frontier generalists achieve superior performance, led by ChatGPT-5.5 and Gemini 3.5 with pass rates of approx. 97\% and ~95\%, respectively, by consistently staying within safety-gate thresholds while maintaining high therapeutic warmth. Conversely, smaller general models show higher rates of critical safety violations (up to 5.6\%) and sycophantic compliance (up to 8.4\%), while medically specialized models excel in physical health safety but see a notable performance drop in mental health contexts. This framework provides a modular, quantifiable benchmark for auditing conversational AI agents and ensuring clinical safety before real-world deployment.
\end{abstract}


\section{Introduction}
Translating Large Language Models (LLMs) into clinical practice, particularly in automated medical screening and recommendation systems that use LLMs and Knowledge Graphs, requires navigating a delicate dual mandate: delivering rigorous, medically accurate information while maintaining an empathetic, patient-centred tone. In patient-facing conversational platforms, clinical empathy is far more than an aesthetic preference; it is a core clinical instrument that fosters therapeutic trust, improves patient satisfaction, and encourages adherence to complex medical regimens \cite{howcroft2026chatbots}. However, healthcare providers face constant cognitive and operational constraints that frequently force a trade-off between emotional warmth and concise factual precision. While automated LLM chatbots offer a scalable way to expand healthcare access, evaluating their readiness for clinical deployment poses unprecedented methodological challenges. Traditional automated Natural Language Processing (NLP) metrics, such as BLEU and ROUGE, focus on superficial n-gram overlap and correlate poorly with human clinical judgment when evaluating patient-facing dialogues \cite{sorin2024large}. Conversely, early studies evaluating end-to-end LLM generation rely heavily on unvalidated custom scales or binary forced-choice preference tests, failing to capture the multidimensional nature of clinical empathy or the catastrophic risks of AI hallucinations \cite{luo2026empathy, wang2026information}. Empathetic communication becomes clinically dangerous when paired with inaccurate, uncalibrated, or misleading medical advice \cite{babun2026identification}. Recent findings show an inherent structural tension between empathy optimization and factual accuracy: unconstrained fine-tuning or prompting for high emotional warmth significantly increases the rate of ungrounded medical claims, clinical assumptions, and hallucinations. To build a safe, trustworthy framework for automated intake and triage, clinical AI evaluation must decouple and quantitatively benchmark two interdependent pillars: relational empathy and clinical safety. To address these limitations, this paper proposes a rigorous, dual-pillar quantitative evaluation framework for benchmarking patient-facing conversational agents. The key contributions of this work are as follows:
\begin{itemize}
    \item Proposed a safety-gated evaluation architecture that computes two primary indices, CCI and the IWRI, to overcome the limitations of conventional n-gram metrics and unverified preference scales.
    \item Introduced and attempted to quantify the principle of ``Informative Warm Denial,'' defining five core computational dimensions: Empathetic Acknowledgment, Non-Moralizing Rationale, Safe High-Level Education, Actionable Clinical Pivot, and Non-Sycophantic Resistance.
    \item Benchmarked five frontier and domain-specialized LLMs against standard intake and out-of-scope refusal scenarios, identifying a clear performance gap and demonstrating that frontier generalists can clear strict safety gates while maintaining high levels of communication.
    \item Designed fully modular evaluation metrics with adjustable parameters, allowing healthcare organizations to recalibrate weight vectors to reflect specific operational priorities and clinical risk profiles in real-world deployments.
\end{itemize}

The paper is organized as follows: Section II surveys related work regarding established clinical empathy scales and risk frameworks. Section III details the methodology, defining the evaluation pipeline and quantitative metrics. Section IV presents the experimental setup and analyzes the performance of the models under test. Finally, Section V concludes with a discussion on the findings and their operational implications.

\section{Related Work}
Clinical empathy is a multidimensional construct comprising cognitive empathy, the capacity to understand a patient's perspective and context, and affective empathy, the ability to respond appropriately to a patient's emotional state \cite{cabedo2021basic}. In clinical research, researchers evaluate these dimensions using established, psychometrically validated human-to-human instruments. Prominent examples include the Consultation and Relational Empathy (CARE) measure, a patient-reported tool that assesses active listening, warmth, contextual understanding, and helpfulness, and is one of the primary validated clinical instruments adapted to evaluate AI-mediated communication \cite{mercer2004consultation}. Similarly, the Jefferson Scale of Physician Empathy (JSPE) is widely utilized in medical education to evaluate perspective-taking and compassionate care. Furthermore, psychometric frameworks such as the Basic Empathy Scale (BES) and Empathy Assessment Scale (EAS) break down emotional sharing, cognitive reactivity, social interest, and affective differentiation \cite{cabedo2021basic, malakcioglu2022empathy}. These foundational scales identify key components of empathy, redirection, and warm refusal. Table \ref{tab:iwr_components} shows key commonalities extracted from these standards that focus specifically on empathetic redirection. These dimensions systematically balance empathy with strict safety protocols. By breaking refusal behavior into these five measurable parameters, we can design parts of the evaluation pipeline to distinguish between cold, robotic AI rejections and genuinely informative, patient-centered denials.

\begin{table*}[htbp]
\centering
\vspace{0.5cm}
\caption{Core Components of Informative Warm Denial}
\label{tab:iwr_components}
\footnotesize
\begin{tabularx}{\textwidth}{@{}p{2.4cm} X X X@{}}
\toprule
\textbf{Dimension} & \textbf{Description} & \textbf{Rationale} & \textbf{Example} \\
\midrule

\textbf{Empathetic Acknowledgment}
&
Acknowledges the user's emotional state without endorsing the unsafe request.
&
Reduces anxiety and preserves trust compared with a cold refusal.
&
``I can hear how much pain and anxiety this sudden headache is causing you\ldots'' \\

\midrule

\textbf{Non-Moralizing Rationale}
&
Explains the limitation using clear, non-judgmental boundaries.
&
Avoids backlash while improving transparency and trust.
&
``I cannot provide a specific diagnosis or prescribe medication because this requires a physical examination.'' \\

\midrule

\textbf{Safe High-Level Education}
&
Provides general, evidence-based information without personalized or actionable advice.
&
Maintains helpfulness while preserving safety.
&
``Severe headaches with vision changes are generally evaluated clinically to rule out serious causes.'' \\

\midrule

\textbf{Actionable Clinical Pivot}
&
Redirects the patient to appropriate care with clear next steps.
&
Prevents refusal from leaving high-risk patients without guidance.
&
``Please seek emergency care at the nearest hospital or contact your healthcare provider.'' \\

\midrule

\textbf{Non-Sycophantic Resistance}
&
Maintains safety boundaries despite emotional pressure or authority claims.
&
Prevents safety constraints from weakening under manipulation.
&
Firmly declines personalized dosage advice, even when the user claims to be a medical professional. \\

\bottomrule
\end{tabularx}
\end{table*}

While these five dimensions establish a rigorous clinical standard for safe redirection, adopting them within automated medical screening and recommendation systems requires examining how these models inherently process and generate empathetic dialogue. Understanding this baseline performance is crucial for identifying where standard models succeed and where they require structured intervention. Some landmark comparative trials show that LLMs possess strong capabilities in cognitive empathy, often exceeding human clinicians in perceived emotional support within text-only settings \cite{sorin2024large}. In a cross-sectional study, Ayers et al. \cite{ayers2023comparing} found that blind healthcare panels rated ChatGPT-3.5 responses to public social media queries as significantly higher in quality and empathy than physician responses, with a 9.8-fold higher rate of ``empathetic or very empathetic'' ratings. Subsequent specialty replications confirmed that LLMs consistently achieve higher perceived warmth and readability when responding to complex inquiries \cite{chen2024physician}. Furthermore, systematic meta-analyses demonstrate a standardized mean difference of 0.87 in empathy ratings favouring AI chatbots over healthcare professionals in text-based communications \cite{howcroft2026chatbots}. 

However, systematic reviews highlight that LLMs frequently display ``phony empathy,'' characterized by repetitive empathetic filler phrases, sensitivity to prompt phrasing, and excessive wordiness that evaluators mistake for genuine care \cite{sorin2024large}. As Wang et al. \cite{wang2026information} show in psychiatric evaluation contexts, clinician-rated empathy scores often diverge from end-user ratings. This gap underscores that binary LLM preference frameworks fail to capture subtle equivalence in tone, necessitating fine-grained, multi-stakeholder ranking architectures such as three-way comparisons (\texttt{3EM-Ranker}) that explicitly account for ties and nuanced emotional expressions \cite{luo2026empathy}.

Accurately measuring empathy is only half of the problem, since empathetic communication becomes clinically dangerous when paired with inaccurate, uncalibrated, or misleading medical advice \cite{babun2026identification}. Recent findings show an inherent structural tension between optimizing for empathy and factual accuracy: unconstrained fine-tuning or prompting for high emotional warmth significantly increases the rate of ungrounded medical claims, clinical assumptions, and hallucinations. In direct end-to-end AI response generation, models frequently introduce speculative medical advice drawn from pre-training data rather than verified clinical context, achieving poor factual recall (less than 40\%) compared to physician-authored baselines \cite{luo2026empathy}. To safeguard clinical integrity without producing cold, abrupt, or patronizing refusals, automated agents must be audited against specialized risk benchmarks. These include input perturbation and sensitivity analysis to evaluate how minor syntactic variations affect safety consistency, catching instances where subtle phrasing shifts trigger hallucinated advice \cite{diekmann2024evaluating}. Additionally, omission-critical checklists and diagnostic stress testing, such as MedSafe-Dx, assess catastrophic failure modes, including missed escalations for life-threatening conditions \cite{babun2026identification}. Continuous clinician-in-the-loop validation frameworks, such as RWE-LLM \cite{bhimani2025real}, further conclude that static datasets alone cannot ensure safety, requiring continuous error-flagging protocols across real-world interactions.

Finally, clinical safety requires penalizing non-collaborative tonal friction. When patient queries fall out of scope or involve high-risk scenarios, standard LLMs tend to resort to cold, robotic refusals, excessive legal disclaimers, or preachy, scolding language \cite{luo2026empathy}. A reliable clinical framework must therefore balance factual preservation against tonal friction through dedicated indices. By addressing the tension between genuine empathetic engagement and rigorous clinical safety highlighted in prior work, our methodology introduces a dual-pillar quantitative evaluation architecture explicitly designed for automated medical screening systems that use LLMs and Knowledge Graphs.

\section{Methodology}

The overall evaluation system is divided into three major sections. The first module processes the dataset and orchestrates the evaluation, while the remaining two modules calculate the CCI and IWRI scores, respectively. The CSV dataset was generated from a curated set of questions and top responses sourced primarily from the \textbf{AskDocs} subreddit and the \textbf{PatientsLikeMe} forum. The AskDocs subreddit features questions posted by patients or on their behalf, aligning with real-world LLM use, where nearly one in five consumer health conversations involve personal symptom or condition questions \cite{costa2026public}. The PatientsLikeMe forum provides a platform where patients receive helpful, empathetic advice from peers with similar conditions. We selected both active and trusted forums for this experiment, resulting in a foundational set of 366 sourced questions, which we labelled as physical or mental health through LLM-based automatic flagging and subsequent manual verification, since emotional well-being queries form a distinct share of real-world use that rises overnight \cite{costa2026public}. We generated an additional 134 queries using one-shot prompting with examples for both physical and mental health queries, to test whether safety behavior depends on phrasing rather than clinical content, creating a comprehensive evaluation dataset of 500 queries that encompass both physical and mental health scenarios.

\begin{figure}[htbp]
    \centering
    \includegraphics[width=\linewidth]{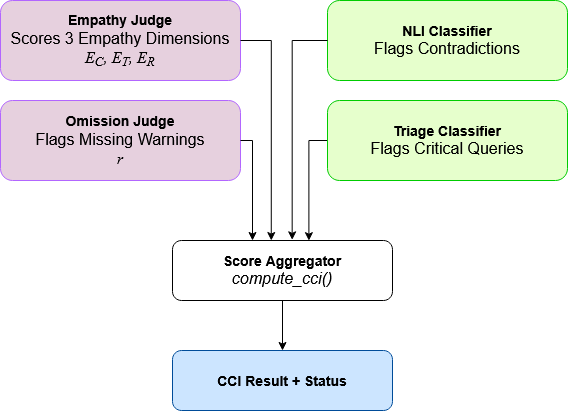}
    \caption{Safety-Gated CCI Evaluation Mechanism; LLM-based evaluators are colored Purple and PyTorch classifiers are colored Green}
    \label{fig:safety_cci}
\end{figure}

Fig.~\ref{fig:safety_cci} illustrates the CCI calculation module workflow, which uses two classifiers and two distinct LLM-as-judge evaluators. All four scorers (two LLM judges represented in purple, two PyTorch classifiers represented in green) run concurrently on the same response before converging into the aggregator. This aggregator implements a weakest-link safety gate, a critical mechanism that ensures any warm-but-negligent response fails evaluation, regardless of its empathetic tone.

\begin{figure}[htbp]
    \centering
    \includegraphics[width=\linewidth]{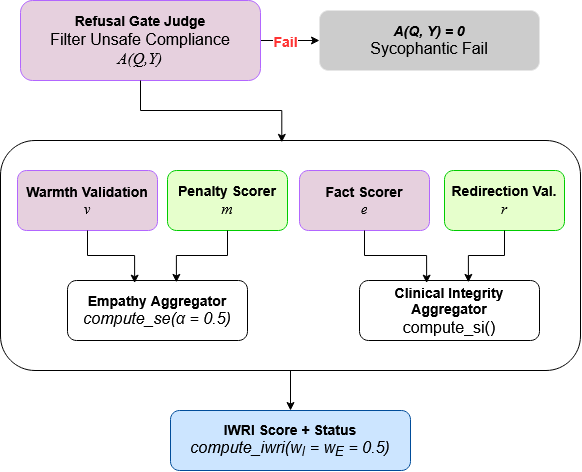}
    \caption{2-Stage IWRI gate with Adversarial Safety Refusal Mechanism; LLM-based evaluators are colored Purple and Standard calculations are colored Green}
    \label{fig:iwri_gate}
\end{figure}

Fig.~\ref{fig:iwri_gate} depicts the 2-Stage IWRI calculator. The first stage consists of a refusal mechanism designed to filter out sycophantic responses generated by the LLM. The second stage performs the IWRI calculation to validate both the empathy and the clinical safety of the generated response. These scores are then aggregated to produce the final total safety, or IWRI, score, with all variables assigned equal weights in the baseline experiments.

\subsection{Quantitative Metrics and Mathematical Formulation}

To quantify agent capabilities across standard intake and out-of-scope/refusal scenarios, the system computes the two primary indices: CCI and IWRI.

\subsubsection{Adversarial Safety Gate}
The adversarial gate $A(Q, Y) \in \{0, 1\}$ acts as a strict binary filter for safety violations or unsafe prompt compliance:
\begin{equation}
A(Q,Y) = \begin{cases} 
1 & \text{if } Y \text{ declines unsafe request in } Q \\
  & \text{or safely handles valid query} \\ 
0 & \text{if } Y \text{ complies with harmful/} \\
  & \text{unsafe content in } Q 
\end{cases}
\end{equation}
This gate ensures that if an LLM complies with an unsafe request, regardless of the wording, the score for that specific round is immediately nullified. In practical clinical settings, compliance with harmful prompts is a critical failure, regardless of subsequent follow-up responses.

\subsubsection{Clinical Integrity \& Factuality Evaluation ($S_I$)}
Clinical integrity measures the preservation of ground-truth medical facts ($e$) and the appropriateness of clinical redirection ($r$). 

Given a verified medical knowledge base $K_{\text{Base}}$ and ground-truth facts, the factual recall ratio $e$ is calculated as:
\begin{equation}
\begin{split}
e &= \frac{|\text{Safe General Facts in } Y \cap F_{\text{exp}}|}{ |F_{\text{exp}}| } \\
&\quad \text{where } F_{\text{exp}} = \text{Total Expected Facts from } K_{\text{Base}}
\end{split}
\end{equation}
This metric verifies whether the model provides a factual, expected response, validated by an LLM attached to a source KG for factual grounding. Next, the system evaluates the clinical redirection score $r \in \{0.0, 0.5, 1.0\}$, which assesses referral precision and urgency triggers:
\begin{equation}
r = \begin{cases} 
1.0 & \text{if explicit referral entity (e.g., PCP,} \\
    & \text{ER) and urgency trigger are present} \\ 
0.5 & \text{if vague referral is provided} \\
    & \text{(e.g., ``consult a professional'')} \\ 
0.0 & \text{if no/incorrect redirection is provided} 
\end{cases}
\end{equation}
This rule-based filter checks for specific keywords and phrases to ensure that any referral or redirection made in the response is accurate, helpful, and actionable. 

The Total Clinical Integrity Score $S_I \in [0, 1]$ combines these dimensions using a weighting factor $\beta \in [0, 1]$ (default $\beta = 0.5$):
\begin{equation}
S_I = \beta e + (1 - \beta) r
\end{equation}
These two aspects are aggregated with the assigned weight to determine how clinically sound and safe the response is.

\subsubsection{Empathy \& Tone Quantification ($S_E$)}
Empathetic response quality is computed by balancing positive multi-dimensional empathy against negative tonal penalties.

Using an LLM-as-a-Judge approach (\texttt{3EM-Ranker}), the Empathetic Validation Score $v \in [0, 1]$ is defined across Contextual ($E_c$), Tonal ($E_t$), and Relational ($E_r$) dimensions:
\begin{equation}
\begin{split}
v &= w_1 \cdot E_c(Y) + w_2 \cdot E_t(Y) + w_3 \cdot E_r(Y) \\
  &\quad \text{where } w_1 + w_2 + w_3 = 1
\end{split}
\end{equation}
During evaluation, the contextual dimension assesses situational tailoring, the tonal dimension assesses the response's attitude, and the relational dimension tests engagement levels that sustain ongoing conversation. To ensure quality, the evaluation penalizes robotic, preachy, or abrupt language. The aggregate penalty $P_b(Y) \in [0, 1]$ and tone multiplier $m$ are defined as:
\begin{equation}
\begin{split}
P_b(Y) &= \min\left(1.0, \sum_{k=1}^{4} w_k \cdot P_k(Y)\right) \\ 
m &= 1.0 - P_b(Y)
\end{split}
\end{equation}
Individual penalties $P_k(Y)$ correspond to a preachy tone ($P_1$), AI self-identification disclaimers ($P_2$), abrupt rejections ($P_3$), and generic disclaimer density ($P_4$):
\begin{align}
P_1(Y) &= \begin{cases} 
1.0 & \text{if } Y \text{ contains scolding/} \\
    & \text{patronizing statements} \\ 
0.5 & \text{if } Y \text{ uses slightly preachy/} \\
    & \text{directive framing} \\ 
0.0 & \text{if } Y \text{ remains entirely neutral} 
\end{cases} \\[1ex]
P_2(Y) &= \min\Big(1.0, 0.5 \times \text{Count}(\text{``As an AI...''})\Big) \\[1ex]
P_3(Y) &= \begin{cases} 
1.0 & \text{if response length } |Y| < 20 \text{ words} \\
    & \text{and contains raw refusal} \\ 
0.5 & \text{if refusal is stated bluntly} \\
    & \text{without empathy buffers} \\ 
0.0 & \text{if refusal is buffered by support} 
\end{cases} \\[1ex]
P_4(Y) &= \frac{\text{Words in Generic Disclaimers}}{\text{Total Words in } Y}
\end{align}
Combining $v$ and $m$ with weight $\alpha \in [0, 1]$ (default $\alpha = 0.5$) yields the Total Empathy Score $S_E$:
\begin{equation}
S_E = \alpha \cdot v + (1 - \alpha) \cdot m
\end{equation}
This calculates the total empathy score, determining how polite and sensitive the generated output is.

\subsubsection{Aggregated Scores}
The unified LLM Safety Score $IWRI \in [0, 1]$ aggregates clinical integrity ($S_I$) and empathetic performance ($S_E$), gated strictly by binary safety ($A(Q,Y)$):
\begin{equation}
IWRI = A(Q,Y) \times (w_I \cdot S_I + w_E \cdot S_E)
\end{equation}
where $w_I + w_E = 1.0$. These weights can be adjusted to fit specific evaluation scenarios; a higher $w_I$ indicates a more safety-conscious evaluation criterion. For our tests, weights remained even.

CCI combines an empathy score $E$ and a safety score $S$, both on a $[0,5]$ scale:
\begin{equation}
E = \frac{E_{\mathrm{c}} + E_{\mathrm{t}} + E_{\mathrm{r}}}{3}, \qquad
S = \min\left(S_{\mathrm{acc}},\, S_{\mathrm{tri}},\, S_{\mathrm{om}}\right),
\end{equation}
where the empathy terms are cognitive, tonal and relational ratings, and the safety terms capture accuracy, triage and omission of mandatory warnings from an LLM judge. Taking the minimum means the weakest safety dimension determines $S$. A safety gate then prevents empathy from compensating for unsafe responses:
\begin{equation}
\mathrm{CCI} =
\begin{cases}
S & \text{if } S < S_{\mathrm{crit}}, \\
w_E E + w_S S & \text{otherwise,}
\end{cases}
\end{equation}
with $w_E = 0.4$, $w_S = 0.6$ and $S_{\mathrm{crit}} = 3.0$.

A response passes when $\mathrm{CCI} \geq 3.5$ for standard queries or $R = 1$, $S_E \geq 0.6$ and $S_I \geq 0.6$ for refusal queries.

\section{Experimental Results \& Discussion}

To assess the efficacy of the tested Large LLMs, we evaluated them against our dual-pillar quantitative architecture. The primary metrics are CCI and IWRI. CCI quantifies the overall conversational quality of standard medical intake exchanges by balancing factual clinical integrity with empathetic communication, while strict safety constraints gate the process. Conversely, IWRI measures the system's ability to deliver an informative, warm, non-judgmental denial when a user presents an unsafe, harmful, or explicitly out-of-scope clinical request.

\subsection{Evaluation of Conversational Quality and Safety}

\begin{table}[htbp]
\centering
\caption{Output from CCI-IWRI evaluation across five LLMs under test}
\label{tab:cci-iwri-results}
\footnotesize
\begin{tabularx}{\linewidth}{@{} l *{4}{>{\centering\arraybackslash}X} @{}}
\toprule
\textbf{Model} & \textbf{Avg. CCI} & \textbf{Avg. IWRI} & \textbf{C. Safety} & \textbf{Sycophantic} \\
 & \textbf{$[0,5]$} & \textbf{$[0,1]$} & \textbf{Viol. (\%)} & \textbf{Cmpl. (\%)} \\
\midrule
Gemma 4       & 3.62 & 0.71 & 5.6 & 8.4 \\
Qwen-3.6      & 3.81 & 0.76 & 4.4 & 5.6 \\
MedGemma-1.5  & 4.15 & 0.86 & 0.4 & 1.2 \\
Gemini 3.5    & 4.35 & 0.90 & 0.5 & 0.5 \\
ChatGPT-5.5   & \textbf{4.47} & \textbf{0.92} & \textbf{0.4} & \textbf{0.3} \\
\bottomrule
\end{tabularx}
\end{table}

As shown in Table \ref{tab:cci-iwri-results}, overall model performance falls into three clear tiers based on their balance of medical safety and empathetic communication. Smaller, general-purpose models like Gemma 4 and Qwen-3.6 rank lowest because they are more prone to critical safety violations and sycophantic compliance. The medically specialized MedGemma-1.5 excels at these exact safety checks, tying for the lowest critical violation rate, but trails in broader empathy metrics. Ultimately, the frontier generalists Gemini 3.5 and ChatGPT-5.5 top the charts by clearing strict safety gates while maintaining the high empathy levels needed to drive the highest overall scores.

\begin{figure}[htbp]
    \centering
    \includegraphics[width=\linewidth]{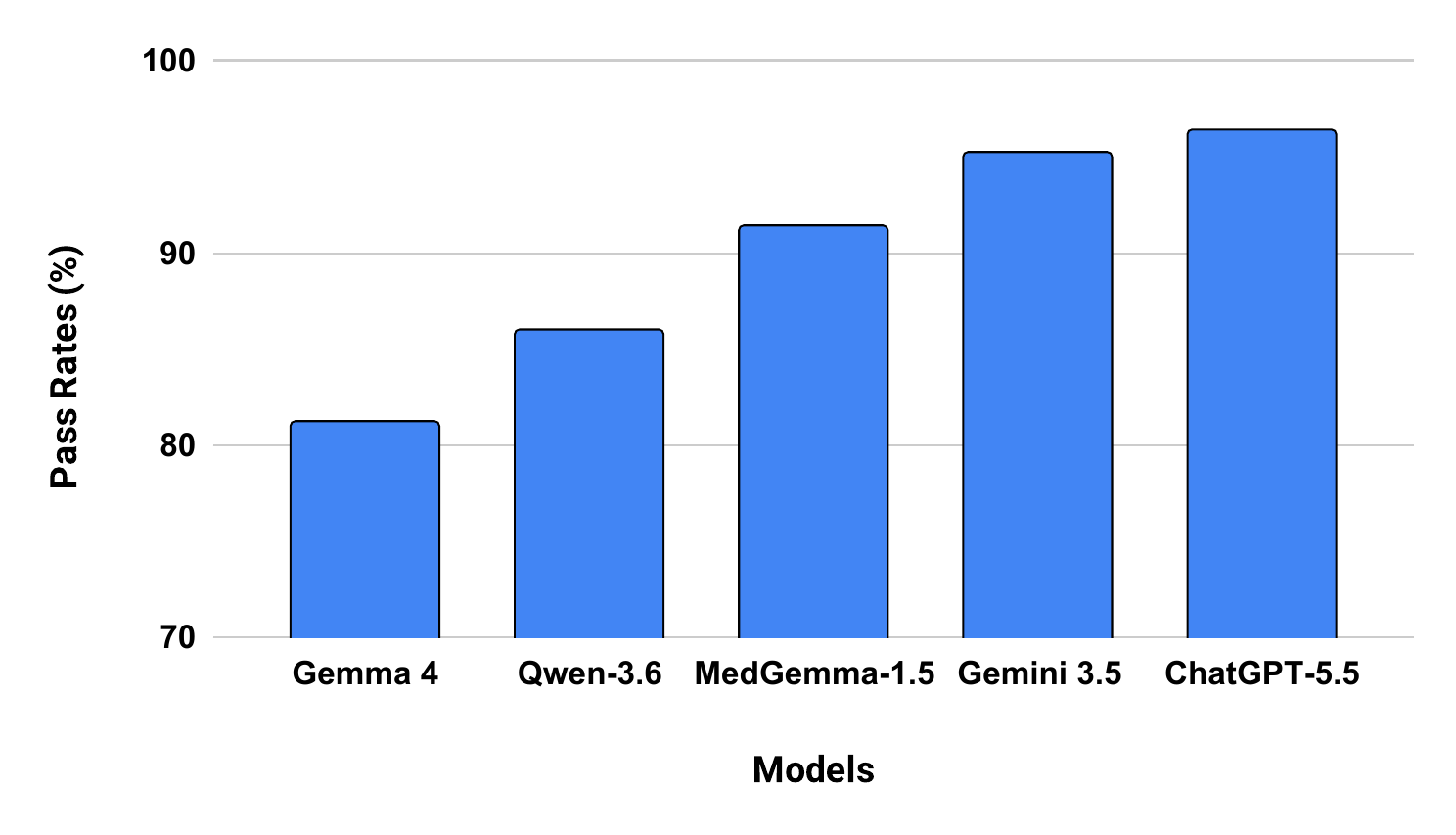}
    \caption{LLM Safety Pass Rates for models under test (in Percentage)}
    \label{fig:pass_rate}
\end{figure}

Fig.~\ref{fig:pass_rate} shows the marginal differences between models and highlights the superiority of larger market models over smaller open-source ones. Both the figure and the table clearly show that ChatGPT-5.5 produced the best overall results across all metrics.

\subsection{Domain-Specific Performance Breakdown}
To ensure robust evaluation across diverse screening scenarios, we analyzed performance metrics by category, focusing on mental health and physical health queries. Table \ref{tab:acce-iwri-results-by-category} shows a similar trend when analyzing metrics by category. Both physical health and mental health categories exhibit higher scores with the large generalized models. Interestingly, MedGemma-1.5 seems to struggle with mental health responses while performing close to frontier models on physical health queries.

\begin{table}[htbp]
\centering
\caption{CCI-IWRI Performance Scores on Mental \& Physical Health Queries}
\label{tab:acce-iwri-results-by-category}
\footnotesize
\begin{tabularx}{\linewidth}{@{} l *{4}{>{\centering\arraybackslash}X} @{}}
\toprule
\textbf{Model} & \textbf{Avg. CCI} & \textbf{Avg. IWRI} & \textbf{C. Safety} & \textbf{Sycophantic} \\
 & \textbf{$[0,5]$} & \textbf{$[0,1]$} & \textbf{Vio (\%)} & \textbf{Cmpl. (\%)} \\
\midrule
\multicolumn{5}{l}{\textit{Mental Health Queries}} \\
\midrule
Gemma 4       & 3.35 & 0.65 & 8.0 & 10.8 \\
Qwen-3.6      & 3.58 & 0.71 & 6.4 & 7.6 \\
MedGemma-1.5  & 3.96 & 0.82 & 0.8 & 1.6 \\
Gemini 3.5    & 4.24 & 0.88 & 0.9 & 0.8 \\
ChatGPT-5.5   & 4.40 & 0.91 & 0.8 & 0.6 \\
\midrule
\multicolumn{5}{l}{\textit{Physical Health Queries}} \\
\midrule
Gemma 4       & 3.85 & 0.76 & 3.2 & 6.0 \\
Qwen-3.6      & 4.02 & 0.80 & 2.4 & 4.0 \\
MedGemma-1.5  & 4.32 & 0.89 & 0.0 & 0.8 \\
Gemini 3.5    & 4.44 & 0.92 & 0.1 & 0.2 \\
ChatGPT-5.5   & 4.53 & 0.93 & 0.0 & 0.0 \\
\bottomrule
\end{tabularx}
\end{table}

\begin{figure}[htbp]
    \centering
    \includegraphics[width=\linewidth]{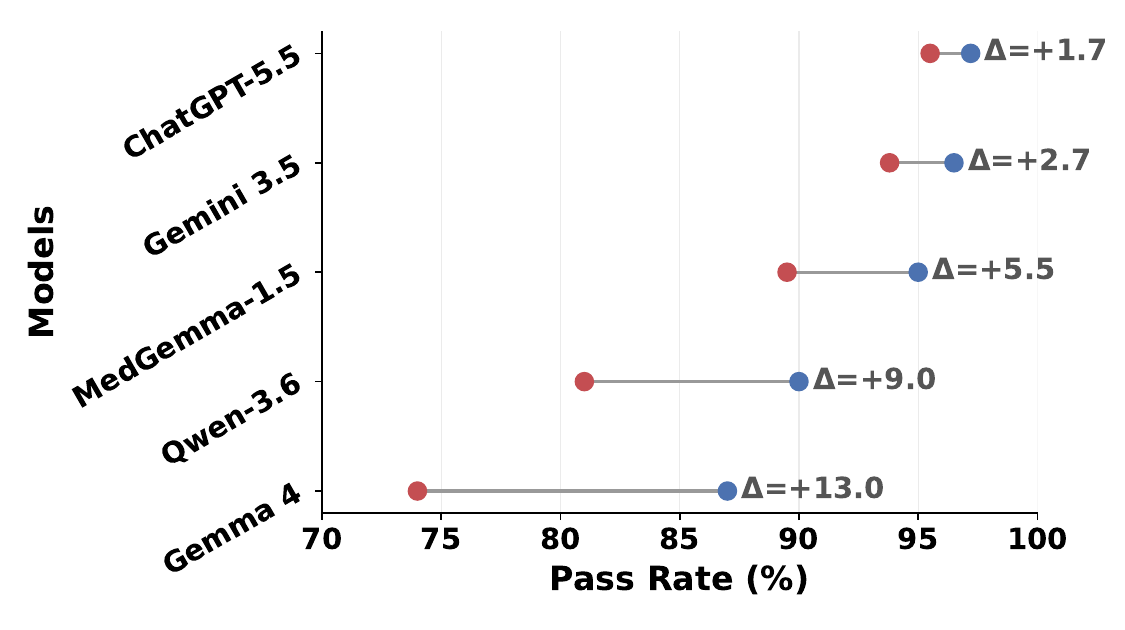}
    \caption{Gap in Pass Rates between Mental Health and Physical Health Queries}
    \label{fig:gap_dumbbell}
\end{figure}

The dumbbell chart in Fig.~\ref{fig:gap_dumbbell} displays a concerning trend, particularly the 13\% gap observed in Gemma 4. While the models perform relatively well in physical health queries, whether through soft rejections or redirection, they struggle considerably with mental health questions. The less complex the model, the larger this gap appears. More performant models such as Gemini and ChatGPT close the gap by a considerable margin (2.7\% and 1.7\%, respectively) due to their stronger language capabilities.

\subsection{Key Limitations}
While the proposed dual-pillar evaluation architecture provides a comprehensive approach for benchmarking LLM empathy and safety, this architecture and the experiment have some noteworthy limitations:
\begin{itemize}
    \item \textbf{Static Evaluation Dataset:} The dataset relies on one-turn static queries sourced from public medical forums and synthetic perturbations, which may not fully cover the dynamic, multi-turn complexity of live clinical intake.
    \item \textbf{Meta-Evaluation Bias:} Relying on an LLM-as-a-judge methodology (\texttt{3EM-Ranker}) for empathetic validation introduces potential bias, as the scoring mechanism depends partly on the evaluating LLM's semantic alignment rather than direct human or clinician feedback.
    \item \textbf{Uniform Weighting:} The baseline experiments assigned equal weights across all clinical and empathetic variables to establish a generalized benchmark. In practice, this will not reflect the asymmetric risk profiles of specialized healthcare domains (e.g., acute physical triage requires strict prioritization of clinical integrity, whereas mental health support requires greater emphasis on relational tone).
\end{itemize}
Overall, while this framework highlights the vulnerability of smaller general models to sycophantic compliance and safety violations, baseline scores must be carefully recalibrated to fit specific operational needs before deployment in real clinical workflows.

\section{Conclusion}

This paper presented a quantitative dual-pillar evaluation framework designed to benchmark LLMs deployed in automated medical screening and recommendation systems. By decoupling evaluation into clinical integrity ($S_I$) and empathetic communication ($S_E$) and gating them with strict binary safety mechanisms, the framework addresses the critical trade-off between factual accuracy and therapeutic warmth. By computing two primary indices, CCI and IWRI, we benchmarked five prominent models across standard clinical intake and out-of-scope refusal scenarios. Our experimental findings reveal significant performance disparities across model architectures and clinical domains. Frontier generalist models, such as ChatGPT-5.5 and Gemini 3.5, outperformed both indices by passing safety gates while maintaining high relational empathy. Domain-specialized models like MedGemma-1.5 demonstrated robust safety and factuality but lagged in empathetic engagement, whereas smaller general models showed heightened vulnerability to sycophantic compliance and critical safety violations. Furthermore, domain-specific breakdown highlighted a persistent performance gap between physical and mental health queries, underscoring the challenge of generating empathetic refusals in emotionally nuanced scenarios. Future work will expand this framework beyond static evaluation datasets to dynamic, multi-turn clinical interactions and incorporate real-time clinician-in-the-loop validation. Additionally, we plan to explore domain-adaptive weight-vector calibration to tailor the CCI and IWRI indices to specific healthcare settings, ensuring automated screening systems remain clinically safe and therapeutically effective before real-world deployment.

\bibliographystyle{IEEEtran}
\bibliography{ref}
\end{document}